\documentclass{article}
\usepackage[natbibapa]{apacite}
\usepackage{url}

\usepackage{arxiv}
\usepackage{amssymb}
\usepackage[utf8]{inputenc} 
\usepackage[T1]{fontenc}    
\usepackage{booktabs}       
\usepackage{amsfonts}       
\usepackage{nicefrac}       
\usepackage{microtype}      
\usepackage{tabularx}
\usepackage{graphicx}
\usepackage{amsmath}
\usepackage{bm}
\usepackage{multirow} 
\usepackage[most]{tcolorbox}
\definecolor{promptblue}{RGB}{0, 0, 0}
\newtcolorbox{promptbox}[1]{
    colback=white,              
    colframe=promptblue,        
    coltitle=white,             
    fonttitle=\bfseries,        
    title={#1},                 
    arc=4pt,                    
    boxrule=1pt,                
    toptitle=3pt,               
    bottomtitle=3pt,            
    left=8pt,                   
    right=8pt,                  
    top=6pt,                    
    bottom=6pt,                 
    parbox=false                
}
\usepackage{authblk} 

\title{Decision Model for Automatic Short Answer Grading}
\author[1]{
Michael Lawrence Castanares\thanks{\texttt{michael@predictivesystems.ai}}
}
\author[1]{Princess Angel Ventures}
\author[1]{Allan Tan}
\affil[1]{Predictive Systems Inc, Ortigas, Pasig City, Philippines, 1605}

\date{\today}

\renewcommand{\shorttitle}{Decision Model for Automatic Short Answer Grading}

\begin{document}
\maketitle

\begin{abstract}
Scaling Automated Short Answer Grading (ASAG) across diverse student responses remains challenging as generative Large Language Models (LLMs) have high response latency and cost in production. Decision Models (DMs) offer a fast, low-cost alternative by framing assessment as direct classification over closed options. While frontier LLMs achieve high grading accuracy, they have 200 - 800 ms latency (inference time) and exhibit dataset-shift sensitivity.  We evaluated DMs (Jev and Laya) and LLMs across benchmark ASAG2024 and novel BetterEd2026 oral-assessment dataset. Jev matched LLM accuracy ($\text{MAE} \approx 0.20$) at roughly one-tenth the latency ($\sim$ 20 ms). We also show that creating rubrics that are atomic and explicit achieves moderate agreement of Jev and human rating (Cohen Kappa, $\kappa = 0.54$). Overall, these findings highlight the potential use Decision Models paired with rubric design to develop enable fast and scalable ASAG models for conversational assessment. 

\end{abstract}

\keywords{Automated Short-Answer Grading, Decision Models, Artificial Intelligence}

\section{Introduction}
Short-answer prompts and self-explanation strengthen learning by requiring students to recall concepts, synthesize ideas, and justify their reasoning in their own words \citep{chi1989, chi1994}. Because responses are linguistically diverse, grading them by hand is time-consuming and prone to rater's bias. 
Automated grading can scale self-explanation learning while addressing inefficiencies and biases in human graders.

Automated Short Answer Grading (ASAG) system assigns a grade to a student answer by comparing one or more correct answers \citep{mohler2009}. ASAG systems must address three core challenges: factual correctness, linguistic diversity, and inter-rater agreement. First, ASAG system needs to evaluate factual content and semantic correctness overcoming realization variance - as students express identical semantic ideas using divergent syntactic structures (e.g., active versus passive voice, use of common to domain specific terms). Second, the system must accurately navigate partial correctness, minor omissions, and fundamental errors while remaining robust to spelling errors. Third, the system must align with expert ratings - which are inherently subject to human biases, fatigue, and inter-rater variability.

Large Language Models (LLMs) (also known as auto-regressive systems) addresses these ASAG challenges with their multi-step reasoning capability. LLMs are capable rubric-guided evaluation and pairing numerical grades with qualitative feedback \citep{zheng2023judging, bexte2022similarity, fischer2025nodegrade}. Frameworks adopting LLM-as-a-judge paradigms allow generative models to evaluate multi-step reasoning against structured criteria, offering detailed qualitative explanations along with numerical marks \citep{zheng2023judging, fischer2025nodegrade, urrutia2025unsupervised}. Despite these advantages, LLMs exhibit severe operational limitations such as: computational overhead\citep{nandakishore2026laya, bexte2024strengths}, API costs \citep{fischer2025nodegrade, bexte2024strengths}, and vulnerable to adversarial exploitation \citep{filighera2020fooling, zhao2026answer}.

Decision Models (DMs) (also known as non-auto-regressive models) present a compelling alternative for constrained assessment tasks \citep{nandakishore2026laya, li2026jev}. Unlike LLMs that sequentially decode open-ended text, DMs frame assessment as a direct classification problem over a closed, typed-label space (e.g., categorical score bins, rubric criteria, or binary correctness) \citep{nandakishore2026laya}.  DMs estimate discrete probability distributions over defined options in a single forward pass. This classification-oriented inference eliminates text generation overhead, significantly reducing token-dependent latency and computational costs \citep{nandakishore2026laya}. However, whether DMs can match frontier LLMs in grading accuracy and how rubric design shapes inter-rater agreement of models (DMs and LLMs) and human remains unclear.

In this study, we explore the application of DMs to ASAG task. Our contribution focuses on answering the following Research Questions (RQs):

\begin{enumerate}
    \item \textbf{RQ1}. Can Decision Models match LLM judges in ASAG accuracy, and at what speed?
    \item \textbf{RQ2}. What impacts human-rater agreement in a rubric-based evaluation of ASAG task?
    \item \textbf{RQ3}. How does rubric structure shape inter-rater agreement?
\end{enumerate}

\textbf{RQ1: DMs show similar accuracy with LLMs but at an order of magnitude faster.} Across ASAG2024 and the oral-assessment BetterEd2026 dataset, the DM Jev achieves accuracy comparable to frontier LLMs (MAE=0.20) while running at roughly one-tenth the latency (see Section \ref{sec:pareto}). In contrast, open-weight Laya models show poor  out-of-the-box transfer without task-specific fine-tuning. 

\textbf{RQ2: Inter-rater agreement depends on evaluation type and rating }. In student-reference answer pair evaluation(E1), models exhibit positive score bias of +0.10 (Jev) and +0.07 (Gemini-3.5-Flash-lite) (see Section \ref{sec:error}). Whereas, with rubric-based evaluation (E2), agreement with human rater is higher in the unmet criteria (rating=0) than in the met criteria (rating=1) (see Section \ref{sec:interrater}).

\textbf{RQ3: The use of atomic and explicit criteria achieves higher inter-rater agreement, while dataset shift remains a risk.} Revising BetterEd2026 rubrics from varied phrasing into atomic (single-concept) and explicit (action-verb-anchored, e.g., state, mention, say) criteria raised Jev's inter-rater agreement from $\kappa = 0.45$ to $0.54$ ($p < 0.10$) (see Section \ref{sec:improv}). Still, MAE variation across ASAG2024 subsets and higher error on DM variant Laya demonstrates the risk of unmonitored dataset shift, making continuous production monitoring and targeted fine-tuning on human-labeled data essential as student responses and prompts evolve.
\section{Related Works}

\subsection{Automated Short-Answer Grading (ASAG)}

ASAG assigns a grade to a short free-text answer \citep{burrows2015}, usually by comparing it with one or more correct answers \citep{mohler2009}. The task is hard because students answer in their own words. The same idea can be worded in many ways, an answer can contain the expected keywords while still being wrong \citep{bexte2024strengths}, and answers can be partially correct \citep{dzikovska2013}.

Early ASAG systems such as C-rater scored answers against model answers authored for each question \citep{leacock2003c}. Later methods computed text similarity between student and reference answers using expert-crafted semantic metrics \citep{mohler2009, mohler2011learning}. More complex pre-trained BERT models grades answer pair using sentence embeddings allowing for more diverse textual representation \citep{sung2019pre, bexte2022similarity}. These models need graded text answers for model training, and their performance drops on unseen questions and domains \citep{dzikovska2013, bexte2024strengths}. Generative LLMs can grade an unseen question from a prompt. On the ASAG2024 benchmark, GPT-4o had the lowest error among the graders tested \citep{meyer2024}, but zero-shot agreement with human scores varies widely between datasets \citep{chamieh2024}. Furthermore, traditional XGBoost and Random Forest models can still out-performed a prompted GPT-4o \citep{mello2025}.

\subsection{Generative LLMs and Decision Models for Grading}

A generative LLM produces a grade by writing tokens sequentially. As a judge, it receives the question and the answer, optionally with a reference answer or rubric criteria, and generates a score, often with an explanation \citep{zheng2023judging, rao2026a}. Every graded answer requires a generation call, so latency and cost grow with the number of answers and tokens generated.

A decision model (DM) makes the scoring decision directly. Given the same input and a fixed set of permitted answers, such as met or unmet, it returns a probability for each answer and writes no free text \citep{rao2026b, nandakishore2026laya}. A grade is already a choice from a closed set, so generated text is not required to obtain it.

Several recent studies compare the two types of judge. \citep{li2026jev} find Jev within three point accuracy with GPT-6 when the verdict can be read from the text, at a 0.15-second median latency and about 0.36\% of the fee. Jev falls behind when the verdict must be derived, as in mathematics, code, and logic. \citep{rao2026b} give two DMs (Jev and an open reproduction of it) and three LLM judges the same criterion texts on nine panels from seven benchmarks. The LLM judges take 5 to 350 times as long and cost 16 to 357 times as much, yet each DM trails them significantly in at most 6 of 27 comparisons. Jev's significant deficits are all on ordinal criteria; on the two binary panels it matches or exceeds the LLM judges. The open-weight Laya model is weaker: its released checkpoint is under-confident and does not transfer out of distribution \citep{nandakishore2026laya}, and it scores well below Jev on judge benchmarks \citep{li2026jev}.

A DM should therefore be sufficient when the verdict can be read from the text and the decision is binary, and rubric-based short-answer grading has both properties. Two panels in \citep{rao2026b} contain student work, but none of these studies uses short-answer grading datasets or transcribed spoken answers.

\subsection{Rubric-Based Grading and Checking Criteria}

Reference-based grading asks how close the student answer is to a reference answer. A correct answer can be phrased in many ways, so a single reference under-represents them \citep{marvaniya2018creating}, and a single score does not show what is missing. Rubric-based grading breaks the expected answer into specific checks. Each criterion states the content a response must include, each is scored separately, and the total is the sum of the criterion scores \citep{mizumoto2019}. A student may then phrase the answer freely as long as the required content is present.

The rubric wording is part of the grading system. For human raters, rubrics give more reliable scores, especially when they are analytic and topic-specific \citep{jonsson2007}. For automated judges, conflating several requirements in one criterion is a known source of error \citep{rao2026a}, and Jev matches LLM judges on binary criteria while trailing on ordinal ones \citep{rao2026b}.

\subsection{Agreement Between Automated Graders and Human Raters}

Human evaluations serve as the standard that ASAG systems are designed to approximate \citep{bexte2024strengths}. Inter-rater agreement metrics (e.g., Cohen's kappa and Pearson's correlation) were developed to measure the consensus between two or more human graders. However, human evaluators are inconsistent as the grading varies due to fatigue, biases, and differences in grading policies \citep{mohler2011learning, bexte2024strengths}. Modeling the determinants, \cite{pado2022} found answer correctness to be the strongest positive predictor of grader agreement; whereas, answer text length and task difficulty diminish the agreement advantage.

Machine-human agreement provides a metric for calibrating and evaluating ASAG systems. The machine-human agreement captures  alignment of model scoring with human judgement above chance \citep{burrows2015}. In an LLM-as-a-judge pipeline, the agreement metric is used as a statistic to iteratively refine model prompts \cite{zhao2026answer}. However, high model-human agreement does not indicate pedagogical validity. ASAG systems may overfit specific rater habits rather than task logic \cite{nandakishore2026laya}. Thus, pairing machine-human with human-human agreement metrics remains vital to ensure model reliability. 
\section{Methods: Datasets and Models}
To assess the performance of models for ASAG task, we utilized production data from BetterEd platform and benchmark ASAG2024 datasets \citep{meyer2024}.

\subsection{Datasets: ASAG2024 and Bettered}
The ASAG2024 is a compilation of benchmark datasets for ASAG task \citep{meyer2024}. The dataset contains 19,000 question-answer-grade triplets covering several domains such as Physics, Natural Language Processing, Machine Learning, Statistics, and Science Education (accessed via https://huggingface.co/datasets/Meyerger/ASAG2024). The scores across datasets were standardized to range from 0-1.

The ASAG2024 dataset is highly imbalance on sampling, passage length, and mean score (see Table \ref{tab:dataset}). The majority of the collection is taken from ScieEntsBank (n=10,804, \cite{dzikovska2013}) and Beetle (n=3,941, \cite{dzikovska2013}) while minority of samples are from Stita (n=333) and CU-NLP(n=171). The ScieEntsBank and Beetle also show shorter answers with short text (14 words). In contrast, SAF and Stita exhibit longer text, i.e., more than 62 words.

The Better-ed dataset (BetterEd2026) is a sample production data from students enrolled in the Better-ed platform(https://better-ed.ai). The dataset is a compilation of 248 students answers from a multi-turn oral assessment covering topics on Retrieval-Augmented Generation (RAG) and Token optimization. Each entry contains a set of checking criteria (main and secondary). As a preliminary test, the BetterEd2026 dataset was annotated by one of the authors checking criteria whether it was either met($\delta = 1$) or unmet($\delta = 0$). The score for each item is computed as the fraction of the checking criteria met which ranges from [0,1], $S = 1/N\sum_{i=1}^N{\delta(i)}$. The Bettered dataset is well centered with a balanced mean score (score = 0.51) and moderate length of student answers (56 words, median).

\begin{table*}[htbp]
  \centering
  \caption{Text Characteristics of the ASAG2024 and BetterEd2026 dataset.}
  \label{tab:dataset}
  \vspace{5pt}
  \begin{tabular}{llc c cc cc}
    \toprule
    {\textbf{Dataset}} & {\textbf{set}} & {\textbf{count}} & \textbf{score} & \multicolumn{2}{c}{\textbf{student\_words}} & \multicolumn{2}{c}{\textbf{reference\_words}} \\
    \cmidrule(lr){4-4} \cmidrule(lr){5-6} \cmidrule(lr){7-8}
    & & & \textbf{mean} & \textbf{median} & \textbf{IQR} & \textbf{median} & \textbf{IQR} \\
    \midrule
    {\textbf{SciEntsBank}} 
    & train & 8611 & 0.60 & 10 & [6 - 16] & 14 & [9 - 21] \\
    & test  & 2193 & 0.61 & 10 & [6 - 16] & 14 & [10 - 20] \\
    \midrule
    {\textbf{Beetle}} 
    & train & 3179 & 0.67 & 9 & [7 - 12] & 12 & [9 - 14] \\
    & test  & 762  & 0.65 & 9 & [6 - 12] & 12 & [8 - 13] \\   \midrule
    {\textbf{SAF}} 
    & train & 1974 & 0.76 & 56 & [31 - 88] & 62 & [36 - 130] \\
    & test  & 489  & 0.77 & 58 & [32 - 91] & 66 & [43 - 121] \\
    \midrule
    {\textbf{DigiKlausur}} 
    & train & 517  & 0.69 & 50 & [31 - 70] & 52 & [46 - 62] \\
    & test  & 129  & 0.67 & 47 & [34 - 70] & 52 & [46 - 61] \\
    \midrule
    {\textbf{Mohler}} 
    & train & 512  & 0.81 & 14 & [9 - 22] & 12 & [9 - 23] \\
    & test  & 118  & 0.84 & 16 & [9 - 27] & 12 & [11 - 22] \\
    \midrule
    {\textbf{Stita}} 
    & train & 260  & 0.75 & 143 & [92 - 259] & 311 & [240 - 404] \\
    & test  & 73   & 0.68 & 124 & [81 - 208] & 280 & [240 - 404] \\
    \midrule
    {\textbf{CU-NLP}} 
    & train & 137  & 0.29 & 92 & [84 - 155] & 49 & [31 - 67] \\
    & test  & 34   & 0.24 & 84 & [84 - 155] & 49 & [28 - 68] \\    
    \midrule
    {\textbf{BetterEd}} 
    & test  & 248   & 0.51 & 56 & [33 - 94] & 68 & [49 - 92] \\
    \bottomrule
  \end{tabular}
\end{table*}

\subsection{Decision Models (DMs)}
We explored two non auto-regressive DMs namely: Jev(TypeSafe-AI) and Laya(Convaiinnovations, \cite{nandakishore2026laya}). DMs take text input along with multiple-choice or yes/no question and return an answer from the provided selection with mathematically calibrated probabilities \citep{nandakishore2026laya}. By removing the text generation, DMs exhibit faster response times. Jev is a family of decision proprietary models maintained TypeSafe. In contrast, Laya models are open-weight models hosted at huggingface (accessed via https://huggingface.co/convaiinnovations/laya). In particular, we evaluated Jev-latest (jev, Jev-1.14.0 released on October 2026), along with Laya's base(laya) and fine-tuned model (Laya-Typed Decision, layaTD) - a model trained on specific Customer Relationship Management ticket triage, spam filtering, and security guardrails. These models were evaluated out-of-the box without any fine-tuning for the ASAG task.

\subsection{LLM Evaluation Framework}
We used Autorubric \citep{rao2026a} - an open-sourced framework for LLM-as-a-judge paradigm that makes the rubrics explicit, reusable, and auditable. The LLM judges are integrated via API calls. Several State-of-the-Art (SOTA) LLMs were used in the evaluation such as Claude Opus 5.5(claudeO55, Anthropic), Gemini 3.5-Flash-Lite (gemini35FL, Google) and GPT-4.1(gpt41, OpenAI).

We performed two types of evaluation: (E1) reference-student answer pair and (E2) rubric-based evaluation. E1 requires the models to directly compare the student answer against a reference answer and provide a defined normalized score (see \ref{tab:rubricE1}). E1 was applied to ASAG2024 and BetterEd2026 datasets as the question, reference, and student answers are available (see ~\ref{annex:promptsE1}). 

\begin{table*}[htbp]
\centering
\caption{Evaluation Scoring Rubric for E1}
\label{tab:rubricE1}
\begin{tabular}{lll}
\toprule
\textbf{Score} & \textbf{Rating} & \textbf{Description} \\
\midrule
0.00  & Completely wrong  & Incorrect, irrelevant, or contradicts the reference. \\
0.25  & Mostly wrong      & Touches a relevant idea, but the key point is missing or wrong. \\
0.50  & Partially correct & About half the key ideas, or right with a significant error. \\
0.75  & Mostly correct    & The key idea is right but incomplete or slightly imprecise. \\
1.00  & Completely correct & Conveys all key ideas of the reference; wording may differ. \\
\bottomrule
\end{tabular}
\end{table*}

We then explored a more granular rubric-based evaluation with E2. With the availability of rubric-level human annotation in BetterEd2026 dataset, we applied E2 with DM. Each multi-turn student answer was evaluated against a set of rubric-criteria specific to the question and the learning objective (see \ref{annex:promptsE2} for example).

\subsection{Evaluation Metrics and Infrastructure}
Model performance was assessed in terms of accuracy, alignment with human rater, and latency. We consider these metrics important when applying ASAG models into production.

With human ratings as ground truth, we define prediction error as, $e = S_{\text{judge}} - S_{\text{human}}$. We report model bias where positive bias ($e > 0 $, over-estimation) indicates that the model judge marks higher than the human rater; conversely, negative bias is when model judge marks lower than the human rater ($e<0$). We also measured pearson and spearman correlation coefficients to check the directional relationship of the judge and human ratings. In terms of latency, the average processing time per entry (seconds/entry) was used. We also included Cohen's kappa to measure the agreement between the human rater and models. Cohen's kappa is defined as $\kappa = (p_0 - p_e)/(1-p_e)$, where $p_0$ is the observed agreement while $p_e$ is the expected agreement.

The State-of-the-Art LLMs and Jev evaluations were executed via external API requests via subscriptions. In contrast, the open-weight Laya and Laya-TD models were run using Mac M1 computer (8 Neural Core, 16GB Memory). Data processing and statistical analyses were conducted using Python 3.13.
\section{Experiment}
To evaluate which model is suitable with our production data, we designed a three-part experiment and analysis that focuses on accuracy versus latency, investigation of bias, and robustness tests to different generalized student personas.

\subsection{Pareto Frontier}
We first examine the plot of prediction error and latency. Our defined pareto frontier maps the performance (Prediction Error and latency) of different models and ASAG datasets. Our focus is to determine which models are suitable ASAG models for the BetterEd dataset; however, we also recognize that pre-trained models are prone to dataset shift. Thus, we also include model performance of ASAG2024 dataset as benchmark. Our hypothesis is that the suitable model should be accurate, fast, and robust to dataset shift, i.e., predictions error does not largely vary across different datasets.

\subsection{Analysis of Error Distribution}
We further examine the presence of model prediction bias using histogram analysis. With the prediction errors from different models, we measured the histogram statistics and tested whether the bias ($<e>$) is statistically significant (using one-sample Student's t-test). Our hypothesis is that the suitable model should have minimal bias to prevent systematic over- or under-grading. 

\subsection{Model for Inter-rater Agreement}
We adapted the approach of \citep{pado2022} of using mixed-effects logistic regression model to evaluate the determinants of grader agreement. To identify features that influence inter-rater agreement between a human rater and an LLM/DM, we fitted a mixed-effects logistic regression model. The model predicts the log-odds of the agreement: 

\begin{equation}
\label{eqn:logreg}
\log\left[\frac{P_{ij}}{1-P_{ij}}\right] = X_{ij}\beta + Z_{ij}\gamma
\end{equation}

where $P_{ij}$ is the probability of agreement ($Y_{ij}=1$) between human-rater and LLM/DM model $j$ for the rubric-student answer pair $i$. The fixed effects term, $X_{ij}\beta$, captures the population-level association across predictors $X_{ij}$ such as: rubric's text statistics, student's answers text statistics,  and text similarity between rubric and student answer. The random effects term, $Z_{ij}\gamma$, captures the within group relation and accounts for non-independence in the data by incorporating random intercepts for both the rubric-answer pair $i$ and the model $j$.  Because each model $j$ evaluates the same rubric-answer pair $i$, ratings to a given pair are correlated. In particular, some answers are intrinsically more ambiguous or difficult to rate than others. Modeling these item- and model-specific random intercepts isolates item-specific dependency.

We explored several configurations of Equation \ref{eqn:logreg} (see Equations 2-6 in \ref{annex:models}). Equation (2) tests whether inter-rater agreement differs across LLMs/DMs alone. In addition, we also tested the case where ratings can be asymmetric, i.e., it is easier for models to mark an item as met ($r=1$) than unmet ($r=0$) and included similarity metrics with human rating (see Equation (5)). We also tested the addition of text features of rubrics and student answer as predictors of the inter-rater agreement (see Equation (6)).

In choosing the best model among Equations 1-5, we used the following metrics: the Akaike Information Criterion (AIC), Variance-Inflation-Factors (VIF) and classification metrics  (ROC-AUC score, F1-score). The AIC is defined as $AIC= 2k  - 2ln(L)$, where $k$ is the number of parameters in the model and $L$ is the likelihood of the data given the model. A lower $AIC$ is preferred as the metric penalizes models with large number of parameters avoiding over-fitting. As highlighted by \citep{pado2022}, the set of predictors may exhibit strong correlations with each other, multi-collinearity which could inflate the errors in the log-odds coefficients and affect statistical inference. We use VIF, $VIF_i = 1/(1-R_i^2)$, as a metric to monitor the presence and extent of multi-collinearity in the models. We consider VIF < 5 as acceptable.  To lower the VIFs, we mean-centered the text similarity score, $S = S - \bar{S}$. We also set the majority class of rater1 ($r=1$, marked as met) as the baseline.

\section{Results}
\subsection{Pareto Frontier}
\label{sec:pareto}

\begin{figure}[htbp]
\centering
\begin{minipage}{1.0\textwidth}
\includegraphics[width=\textwidth,keepaspectratio]{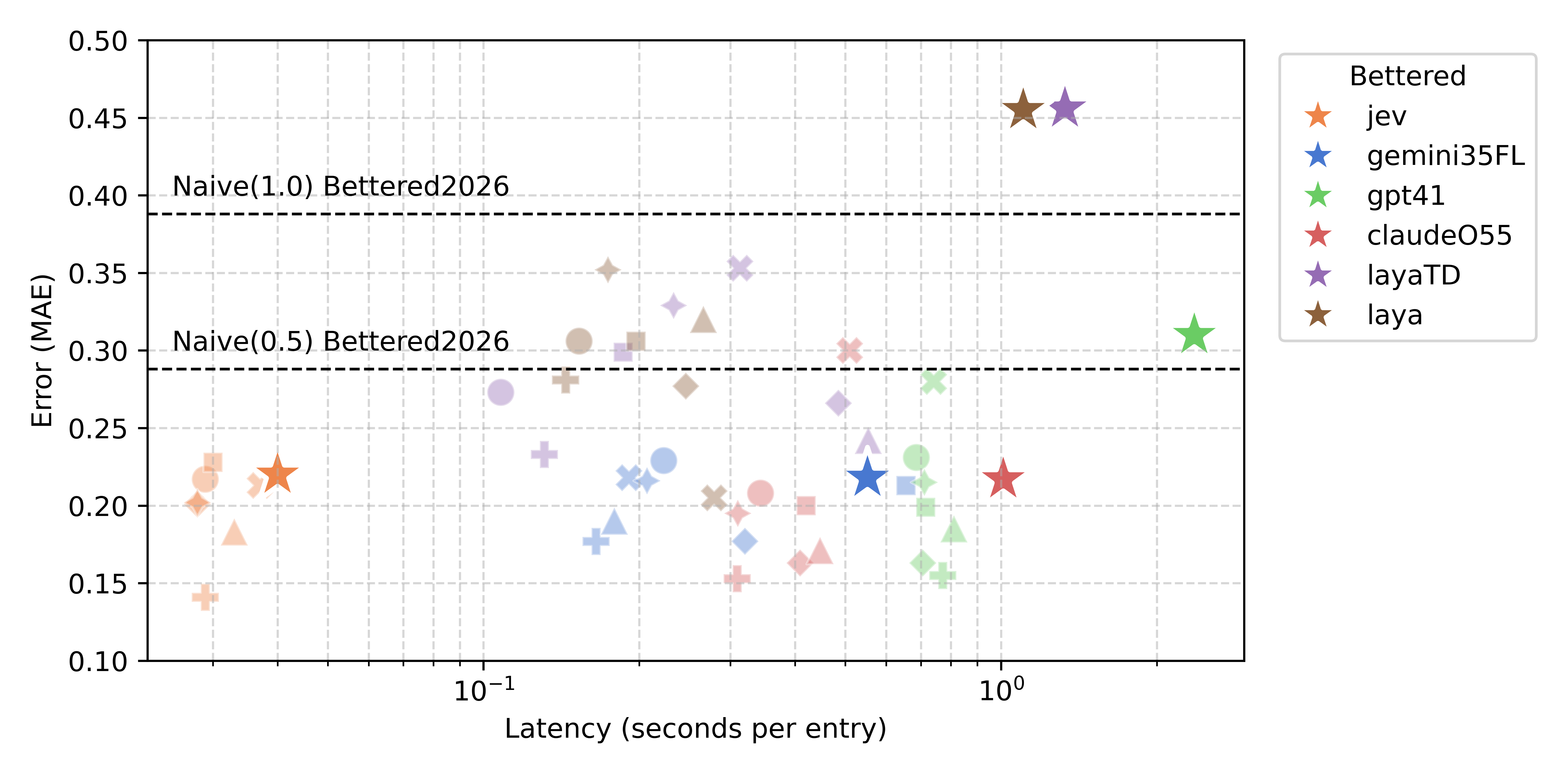}
\caption{The performance of Decision Models and LLMs to ASAG2024 and BetterEd2026 Dataset}
\label{fig:paretofrontier}

\vspace{4pt}
\raggedright\footnotesize
\textit{Note:} The point coordinates $(x,y)$ refer to error and latency. The colors are the models used in the evaluation namely: jev(orange), gemini35FL(blue), gpt41(green), claudeO55(red), layaTD(purple), and laya (brown). The symbols represent the datasets: Beetle (\textcolor{gray}{$\bullet$}), CU-NLP (\textcolor{gray}{$\boldsymbol{\times}$}), DigiKlausur (\textcolor{gray}{$\blacksquare$}), Mohler (\textcolor{gray}{$\boldsymbol{+}$}), SAF (\textcolor{gray}{$\blacklozenge$}), SciEntsBank (\textcolor{gray}{$\star$}), Stita (\textcolor{gray}{$\blacktriangle$}), and BetterEd2026(\textcolor{gray}{$\bigstar$}). Also, we note here that Laya models (Laya, LayaTD) were ran under local M1 hardware while the other models were ran via cloud infrastructure. Thus, Laya's inference latency may well be over-stated.

\end{minipage}
\end{figure}

Figure \ref{fig:paretofrontier} shows the prediction errors of the DM and LLMs with the average latency following E1 evaluation. With BetterEd2026 dataset (indicated by stars), the accuracy of jev and LLMs (gemini35FL, and claudeO55) were comparable except for both laya models where errors were large MAE of 0.45 units. As a control, we computed the error of a Naive models, Naive(0.5) and Naive(1.0), where the predicted scores were fixed to either 0.5 (partially correct) or 1.0(completely correct) for all items. The MAE of the naive models were: 0.288 (for Naive(0.5)) and 0.388(for Naive(1.0)), respectively. Thus, the only suitable models that are more accurate than Naive(0.5) are jev, gemini35FL, and claudeO55.

With E1 evaluation applied to the ASAG2024 dataset, the accuracy and latency of the models show a spread. The accuracy vary between 0.15 to 0.35 units. Jev and gemini35FL show a more consistent MAE (0.15 to 0.25 units) as compared to gpt4.1 and claudeO55. In contrast, Laya models perform poorly across all datasets. In terms of latency, jev was the fastest ($0.035 \pm 0.003$ sec/entry) followed gemini35FL ($0.15 \pm 0.07$ sec/entry), claudeO55 ($0.39 \pm 0.07$ sec/entry) and gpt41 ($0.75 \pm 0.07$ sec/entry). We note here that Laya models were ran under local M1 hardware while the other models were ran via cloud infrastructure. Thus, Laya's inference latency may well be over-stated. Notably, there was a rightward shift in the latency of the LLMs under the BetterEd2026, i.e., an additional 0.40 second delay.

Overall, the pareto frontier shows that jev consistently out-performs the LLMs (gemini35FL, claudeO55, and gpt41) in terms of latency while maintaining accuracy as SOTA LLMs across different datasets (see \ref{annex:pareto} for a summary table of the accuracy and latency of the models). This suggests to be robust to dataset shifts, i.e., there is minimal drop in accuracy when model is applied to novel datasets.

\newpage
\subsection{Error Distribution}
\label{sec:error}
We checked the presence of bias ($<e>$, mean error) in the model prediction (see Table \ref{tab:bias}). Jev and gemini35FL show small but significant over-estimation in their prediction of 0.10 and 0.07 units (SD = 0.30 units), respectively. In contrast, laya models showed large positive prediction bias; whereas, gpt41 tends to under-grade ($<e> = -0.23$). Notably, claudeO55 showed no bias in the prediction.

\begin{table}[htbp!]
\begin{minipage}{1.0\textwidth}
\centering
\caption{The error statistics of model predictions with BetterEd2026}
\label{tab:bias}
\begin{tabular}{lrrrrrr}
\toprule
& \multicolumn{3}{c}{\textbf{Decision Models}} &\multicolumn{3}{c}{\textbf{LLMs}}\\
\cmidrule(lr){2-4} \cmidrule(lr){5-7}
& \textbf{jev} & \textbf{laya} & \textbf{layaTD} & \textbf{gemini35FL} & \textbf{gpt41} & \textbf{claudeO55}\\
\midrule
count &    248 &    248 &    248 &     248 &    233\textdagger &      248\\
mean  &   0.10*** &   0.45*** &   0.45*** &    0.07*** &  -0.23*** &    -0.00 \\
std   &   0.28 &   0.33 &   0.31 &    0.28 &   0.32 &     0.30 \\
min   &  -0.50 &  -0.40 &  -0.20 &   -0.57 &  -1.00 &    -0.75 \\
25\%  &  -0.00 &   0.20 &   0.22 &   -0.10 &  -0.50 &    -0.22 \\
50\%  &   0.00 &   0.50 &   0.50 &    0.00 &  -0.25 &     0.00 \\
75\%  &   0.26 &   0.67 &   0.67 &    0.25 &   0.00 &     0.20 \\
max   &   1.00 &   1.00 &   1.00 &    0.83 &   0.75 &     1.00 \\
\bottomrule
\end{tabular}
\vspace{5pt}

\raggedright\footnotesize\textit{Note:} Values with (***) indicate 1\% statistical significance ($p<0.001$) using one-sample Student's t-test. (\textdagger) 15 entries were not processed by gpt41 due to rate limit error.
\end{minipage}
\end{table}

\subsection {Inter-rater agreement with rubric-evaluation}
\label{sec:interrater}

We experimented with rubric-based evaluation of the student answers (E2). To understand what determines agreement between machine and human raters on E2 evaluation, we analyzed agreement of models (claudeO55, gemini35FL, and jev) with human rating and tested the influence of text characteristics, semantic similarity, and human rating (see \ref{annex:models}).

The modeling exercise shows three key observations. First, agreement is asymmetric with rating, i.e., agreement with human rater is consistently higher on unmet criteria (rating=0) than on met criteria(rating=1). Second, differences in agreement with models are modest. Jev achieves higher overall agreement of 74\% than claudeO55 (70\%). Third, semantic similarity strongly moderates agreement and is dependent on the rating, whereas text length and readability metrics had not significant explanatory power.

We note that these logistic regression models are used for diagnostic rather than predictive purposes. Models yield modest overall fit ($R^2 = 0.016 - 0.090; \text{Macro F1} = 0.62 - 0.66$). Also, Equation $\ref{eq:model4}$ requires human rating which is not readily available during deployment.

\subsection {Better inter-rater agreement with rubric structure}
\label{sec:improv}

Considering the insights in the previous Section \ref{sec:interrater}, we revise the rubrics (referred to as Batch 2) to have the following characteristics: (1) atomic - checks for one concept only, (2) explicit - requires a student to say specific keywords/ideas utilizing bloom trigger verbs (e.g., state, mention, and say) followed by the concept to be checked. We applied the Batch 2 rubrics on the same set student answers as in Batch 1 rubrics. To avoid possible confirmation bias, we had different authors handle the rubric construction and answer rating. One author handled the construction of the Batch 1 and Batch 2 rubrics. Another author was responsible for rating the rubric-answer pairs.

\begin{figure}[htbp]
\centering
\includegraphics[width=0.70\textwidth,keepaspectratio]{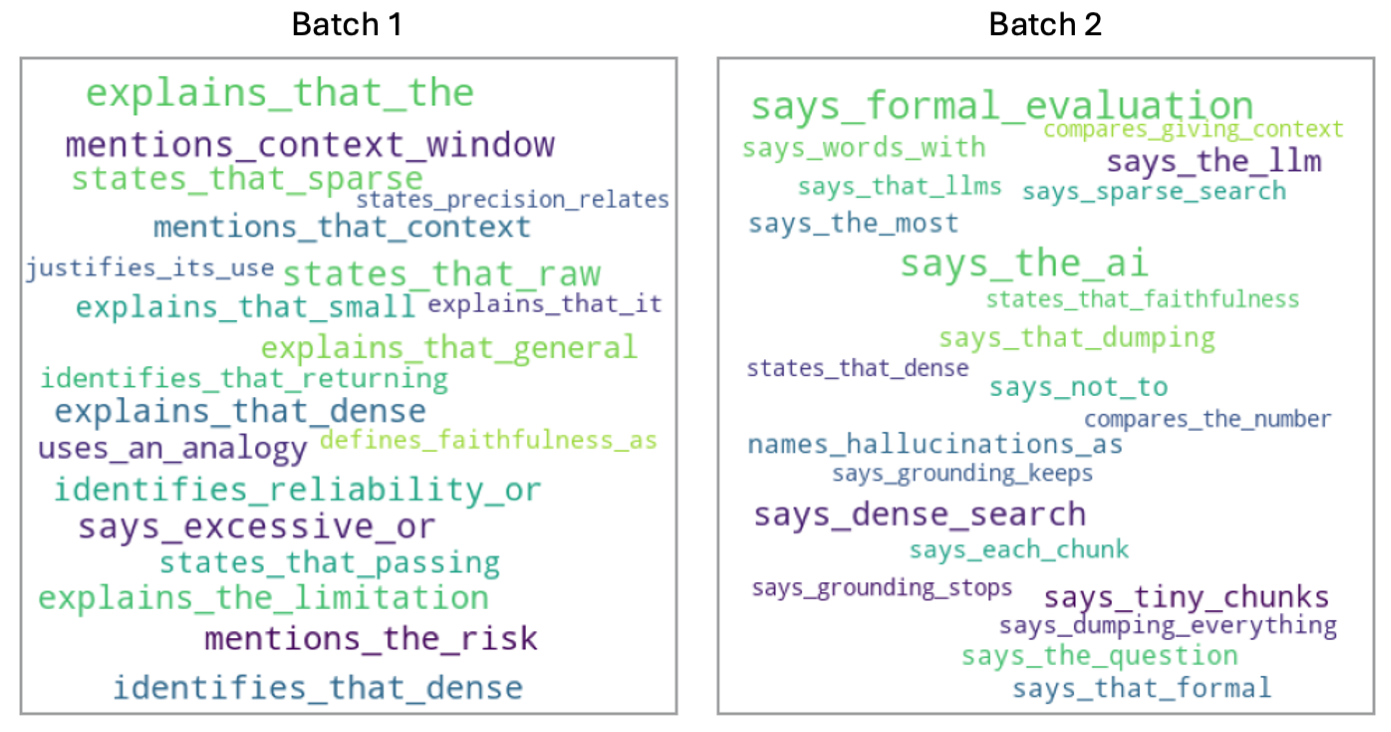}
\caption{A sample set of the first-three-words of the rubrics from Batch 1 and Batch 2 for the BetterEd2026 dataset}
\label{fig:wordcloud}
\end{figure}

Figure \ref{fig:wordcloud} shows the structure of the original (Batch 1) and revised rubrics (Batch 2). For Batch 1, a more diverse use Bloom verbs were used ranging from lower-order (identify, states, describes) and higher-order (justifies, proposes) thinking. For Batch 2, the rubric structure mostly focus on checking whether the student said the target concept (atomic and specific). In Batch 2, majority of the trigger verbs of the rubrics were: say, states, names, and compares.

The revised rubric (Batch 2) forms a new set of evaluation based from the distribution of the number of criteria and human ground truth labels, met (rating=1) and unmet (rating=0). First, the total number of rubrics is different in Batch 2 (N = 757) relative to Batch 1 (N = 848). Second, majority class in Batch 2 were unmet ratings (rating=0, N=551) while the majority class in Batch 1 were met ratings (rating=1, N=566). This demonstrates how refining the rubrics changes the overall ratings. Batch 2 rubric resulted in a shift in evaluation with 73\% (551/757) of the rubric-answer pair marked as unmet. Recognizing that Batch 1 and Batch 2 carry different evaluation, we focus our analysis on determining which rubric is better for inter-rater agreement.

Table \ref{tab:improvement} shows the performance of Jev and Gemini35FL for the two batches of rubrics. Table \ref{tab:improvement}  includes the performance of a Naïve model which chooses the majority class as its prediction. Based on the overall agreement, Jev and Gemini35FL perform better than the Naïve model across both rubic batches. For Batch 1 rubric, the share of agreement for unmet rating (rating=0) was 0.77 (Jev) and 0.78 (Gemini35FL). For Batch 2 rubric, the models show high agreement on unmet rating, i.e., 0.86 (Jev) and 0.79 (Gemini); however, both models struggle to agree on met ratings, 0.69 (Jev) and 0.74 (Gemini). Overall, the model agreement with human rater is moderate ($\kappa \approx 0.44-0.54$, chance-corrected agreement metric). The use of Batch 2 rubric with Jev shows statistically higher inter-rater agreement than Batch 1 ($\kappa = 0.54, \Delta = +0.09$, two-sided $Z$-test, $Z=+1.77, p=0.077 < 0.10$, student-level clustered bootstrap).

\begin{table}[htbp!]
\centering
\begin{minipage}{0.90\textwidth}
\centering
\caption{The inter-rater agreement of different models and batches of rubrics in BetterEd2026 Dataset}
\label{tab:improvement}
\begin{tabular}{lcccccc}
\toprule
 & \multicolumn{2}{c}{Jev} & \multicolumn{2}{c}{Gemini35FL} & \multicolumn{2}{c}{Na\"{i}ve (Majority Class)} \\
\cmidrule(lr){2-3} \cmidrule(lr){4-5} \cmidrule(lr){6-7}
 & batch1 & batch2 & batch1 & batch2 & batch1 & batch2 \\
\midrule
Share of agreement & 0.74 & 0.81 & 0.73 & 0.78 & 0.67 & 0.73 \\
(rating=0) & 0.77 & 0.86 & 0.78 & 0.79 & 0.00 & 1.00 \\
(rating=1) & 0.72 & 0.69 & 0.70 & 0.74 & 1.00 & 0.00 \\
\midrule
Macro F1 & 0.72 & 0.77 & 0.71 & 0.74 & 0.40 & 0.42 \\
Cohen's kappa (S.E. = 0.03) & 0.45 & \textbf{0.54*} & 0.44 & 0.49 & NA & NA \\
\bottomrule
\end{tabular}
\vspace{5pt}

\raggedright\footnotesize\textit{Note:} Batch 1 has 848 rubric-answer pair with majority  having pass/met rating (rating=1, $N=566, 67\%$ of total) while the remaining had unmet score (rating=0, $N=282, 33\%$ of total). In contrast, Batch 2 had 757 rubric-answer pairs with majority having unmet rating (rating=0, $N=551, 73\%$) while the remaining pairs had met score (rating=1, $N=206, 27\%$). Values with (*) indicate 10\% statistical significance using two-sided Z-test.
\end{minipage}
\end{table}

\section{Discussion}
Scaling automated AI tutors requires balancing accuracy and latency. An accurate ASAG model needs to be accurate and reliable when processing volume of assessments (where manual marking becomes challenging). In addition, sub-second latency in ASAG models is important for conversational AI systems to maintain student's attention and engagement. SOTA LLMs exhibit high accuracy in evaluating short answers (e.g., wRMSE = 0.27 for GPT-4o with ASAG2024 dataset, \citep{meyer2024}). However, the LLM's high compute cost, inference latency \citep{li2026jev}, and sensitivity to adversarial manipulation \citep{filighera2020fooling, zhao2026answer} limit its real-time deployment.

We examined the performance of LLMs and DMs to ASAG2024 benchmark \citep{meyer2024} and novel BetterEd2026 datasets. The BetterEd2026 dataset features human annotated rubric criteria in addition to question, student, and reference answer in an ASAG task. We have shown that non auto-regressive DMs are well capable for ASAG tasks. DMs such as Jev showed lower latency (1/10 order of magnitude) while keeping the same accuracy as with SOTA LLMS (Claude Opus 5.5 and Gemini 3.5-Flash-lite) (see Section \ref{sec:pareto}). While Jev falls behind against frontier LLMs on complex derivation and reasoning tasks \citep{li2026jev}, we report that Jev is sufficient for ASAG tasks as accuracy was consistent across different benchmark datasets.  Test for model bias with BetterEd2026 dataset shows that Jev and Gemini-3.5-Flash-lite tend to over-estimate their marking about 0.10 units while claude55 remains centered at zero (in Section \ref{sec:error}). Notably, we found that LLMs exhibited increased latency, added 0.4 second delay in the processing time with the Bettered2026 dataset possibly due to additional input tokens from appending the different rubric criteria. These delays in evaluation could affect the feedback of the downstream model to students that disrupts their attention and learning momentum.

We found that inter-rater agreement depends on the evaluation type. In a student-reference answer pair evaluation (E1), models (jev and gemini35FL) exhibit a small positive bias. In contrast, rubric-level evaluation shows that models tend to stricter - favoring unmet rating (in Section \ref{sec:interrater}). The asymmetry in the agreement could be due to rater subjectivity and bias. These observations support  \citep{pado2022}'s hypothesis where it is easier to mark answers that closely match the reference answer than creative answers.

Furthermore, we improved inter-rater agreement to moderate ($\kappa=0.54$) by updating the rubric to be: (1) atomic - checks for one concept only, (2) explicit - requires a student to say specific keywords/ideas utilizing verbs (e.g., state, mention, and say) followed by the concept to be checked (in Section \ref{sec:improv}). The atomic and explicit characteristic is consistent with previous works that a criterion should measure a single construct and uni-dimensional \citep{rao2026a, mckeown2018heqco}.

\textbf{Gaps and Limitations.}
Some notable limitations in our study are: (1) small domain covered by the BetterEd2026 dataset, (2) single-human annotation and lack of human-human inter-rater agreement, and (3) Changes in the distribution of the ratings with revisions of the rubric which affect inter-rater agreement. First, the BetterEd2026 dataset comprises 248 oral-assessment responses on retrieval-augmented generation and token optimization. In contrast, ASAG2024 varies widely in sample size, answer length, and domain balance. Second, the human-label for our BetterEd2026 dataset was done by one of the author which could be subjective. The limited annotation misses to establish an upper-bound of inter-rater agreement. However, the gains in the shortened inference time with Jev still holds. Third, we recognize that different set of rubrics changes how judgements are made. Other studies have reported that decomposing rubrics into atomic, uni-dimensional criteria reduces criterion conflation and strongly affect the agreement metrics \citep{rao2026a, chamieh2024}, which could explained why Batch 2 rubrics shifted labels toward unmet criteria (73\% unmet) by targeting specific statements, whereas Batch 1 rubrics accommodated broader responses that proved harder for both humans and models to score consistently.

Our results also highlight the risk of dataset shift and the need to continuously monitor performance of pre-trained models on novel production dataset. We found that pre-trained models (jev, gemini35FL, claudeO55, and gpt41) show varied MAE for datasets in ASAG2024. Moreover, we observed how laya and layaTD yielded high MAE with BetterEd2026 dataset. Approaches to minimize dataset shifts are applying: domain adaptation techniques, few-shot learning, or model fine-tuning or retraining.  If there is sufficient production data with human labels, one can fine-tune the laya model to improve its accuracy while taking advantage of the low latency of DMs \cite{nandakishore2026laya}.

Nevertheless, pairing Decision Models with explicit rubrics lets conversational tutors scale self-explanation \citep{chi1989}. Because DMs match LLM-level grading accuracy with fast inference, tutors can keep dialogue moving while students articulate and justify concepts in their own words.
 
\section{Summary and Future Work}
In conclusion, we demonstrate that non-auto-regressive Decision Models—specifically Jev—achieve accuracy comparable to generative LLMs while operating at lower latency for Automated Short Answer Grading across benchmark and oral-assessment datasets. Our error and regression analyses show asymmetric human-model agreement shaped by human rating and semantic similarity. We show that revising rubric criteria into: atomic, explicit, single-concept checks improves inter-rater agreement. While frontier LLMs remain strong generative judges, low-latency decision models paired with well-structured rubrics offer a practical path toward responsive automated grading in conversational learning environments. These results also highlight the need for close collaboration between AI developers and educators, ensuring that fast automated grading is paired with clear criteria and reliable alignment.

\newpage
\bibliographystyle{apacite}
\bibliography{template} 

@techreport{mckeown2018heqco,
  author      = {McKeown, Jessica and Lenarcic Biss,Diane},
  title       = {{HEQCO}'s Guide to Developing Valid and Reliable Rubrics},
  institution = {Higher Education Quality Council of Ontario},
  address     = {Toronto, ON},
  year        = {2018},
  url         = {https://heqco.ca/wp-content/uploads/2020/06/Formatted_Rubric-Guide_FINAL.pdf}
}

@article{chi1994,
title = {Eliciting self-explanations improves understanding},
journal = {Cognitive Science},
volume = {18},
number = {3},
pages = {439-477},
year = {1994},
issn = {0364-0213},
doi = {10.1016/0364-0213(94)90016-7},
author = {Michelene T.H. Chi and Nicholas {De Leeuw} and Mei-Hung Chiu and Christian Lavancher}
}

@article{chi1989,
  title={Self-explanations: How students study and use examples in learning to solve problems},
  author={Chi, Michelene TH and Bassok, Miriam and Lewis, Matthew W and Reimann, Peter and Glaser, Robert},
  journal={Cognitive science},
  volume={13},
  number={2},
  pages={145--182},
  doi={10.1207/s15516709cog1302_1},
  year={1989},
  publisher={Elsevier}
}

@misc{castanares2026,
  title         = {Evaluation of pre-trained models for pedagogical assessment of novel AI-assisted educational questions},
  author        = {Castanares, Michael Lawrence and Ventures, Princess Angel and Tan, Allan},
  publisher = {arXiv preprint},
  year          = {2026},
  eprint        = {2609.27749},
  archivePrefix = {arXiv},
  primaryClass  = {cs.AI},
  url           = {https://arxiv.org/abs/2609.27749},
  doi           = {10.48550/arXiv.2609.27749}
}

@article{pado2022,
  author  = {Pad{\'o}, Ulrike and Pad{\'o}, Sebastian},
  title   = {Determinants of grader agreement: An analysis of multiple short answer corpora},
  journal = {Language Resources and Evaluation},
  year    = {2022},
  volume  = {56},
  number  = {2},
  pages   = {387--416},
  doi     = {10.1007/s10579-021-09547-3}
}

@inproceedings{dzikovska2013,
    title = "{S}em{E}val-2013 Task 7: The Joint Student Response Analysis and 8th Recognizing Textual Entailment Challenge",
    author = "Dzikovska, Myroslava  and
      Nielsen, Rodney  and
      Brew, Chris  and
      Leacock, Claudia  and
      Giampiccolo, Danilo  and
      Bentivogli, Luisa  and
      Clark, Peter  and
      Dagan, Ido  and
      Dang, Hoa Trang",
    editor = "Manandhar, Suresh  and
      Yuret, Deniz",
    booktitle = "Second Joint Conference on Lexical and Computational Semantics (*{SEM}), Volume 2: Proceedings of the {S}eventh {I}nternational {W}orkshop on {S}emantic {E}valuation ({S}em{E}val 2013)",
    month = jun,
    year = "2013",
    address = "Atlanta, Georgia, USA",
    publisher = "Association for Computational Linguistics",
    url = "https://aclanthology.org/S13-2045/",
    pages = "263--274"
}

@misc{rao2026a,
      title={Autorubric: A Unified Framework for Rubric-Based {LLM} Evaluation},
      author={Delip Rao and Chris Callison-Burch},
      year={2026},
      eprint={2603.00077},
      publisher = {arXiv preprint},
      archivePrefix={arXiv},
      primaryClass={cs.CL},
      url={https://arxiv.org/abs/2603.00077}
}

@misc{rao2026b,
    title={Decision Models vs. {LLMs} as Rubric Judges: Cheaper, Faster, and Wrong in the Same Places},
    author={Delip Rao and Chris Callison-Burch},
    year={2026},
    eprint={2609.29769},
    archivePrefix={arXiv},
    publisher = {arXiv preprint},
    primaryClass={cs.CL},
    url={https://arxiv.org/abs/2609.29769}
}

@inproceedings{mello2025,
author = {Ferreira Mello, Rafael and Pereira Junior, Cleon and Rodrigues, Luiz and Pereira, Filipe Dwan and Cabral, Luciano and Costa, Newarney and Ramalho, Geber and Gasevic, Dragan},
title = {Automatic Short Answer Grading in the LLM Era: Does GPT-4 with Prompt Engineering beat Traditional Models?},
year = {2025},
publisher = {Association for Computing Machinery},
address = {New York, NY, USA},
doi = {10.1145/3706468.3706481},
booktitle = {Proceedings of the 15th International Conference on Learning Analytics and Knowledge},
pages = {93--103},
numpages = {11},
location = {Dublin, Ireland},
series = {LAK '25}
}

@article{burrows2015,
  author  = {Burrows, Steven and Gurevych, Iryna and Stein, Benno},
  title   = {The Eras and Trends of Automatic Short Answer Grading},
  journal = {International Journal of Artificial Intelligence in Education},
  year    = {2015},
  volume  = {25},
  number  = {1},
  pages   = {60--117},
  doi     = {10.1007/s40593-014-0026-8}
}

@inproceedings{meyer2024,
author = {Meyer, G{\'e}r{\^o}me and Breuer, Philip and F{\"u}rst, Jonathan},
title = {ASAG2024: A Combined Benchmark for Short Answer Grading},
year = {2024},
isbn = {9798400706042},
publisher = {Association for Computing Machinery},
address = {New York, NY, USA},
doi = {10.1145/3649409.3691083},
booktitle = {Proceedings of the 2024 on ACM Virtual Global Computing Education Conference V. 2},
pages = {322--323},
numpages = {2},
location = {Virtual Event, NC, USA},
series = {SIGCSE Virtual 2024}
}

@inproceedings{mohler2009,
    title = "Text-to-Text Semantic Similarity for Automatic Short Answer Grading",
    author = "Mohler, Michael  and
      Mihalcea, Rada",
    editor = "Lascarides, Alex  and
      Gardent, Claire  and
      Nivre, Joakim",
    booktitle = "Proceedings of the 12th Conference of the {E}uropean Chapter of the {ACL} ({EACL} 2009)",
    month = mar,
    year = "2009",
    address = "Athens, Greece",
    publisher = "Association for Computational Linguistics",
    url = "https://aclanthology.org/E09-1065/",
    pages = "567--575"
}

@misc{nandakishore2026laya,
      title={Laya as a Typed Probabilistic Assessor: An Independent Reproduction and a Preregistered Study of Calibration and Selective Escalation},
      author={Gowthamkumar Nandakishore},
      year={2026},
      eprint={2609.33843},
      archivePrefix={arXiv},
      primaryClass={cs.AI},
      url={https://arxiv.org/abs/2609.33843},
  publisher = {arXiv preprint}
}

@inproceedings{mohler2011learning,
    title = "Learning to Grade Short Answer Questions using Semantic Similarity Measures and Dependency Graph Alignments",
    author = "Mohler, Michael  and
      Bunescu, Razvan  and
      Mihalcea, Rada",
    editor = "Lin, Dekang  and
      Matsumoto, Yuji  and
      Mihalcea, Rada",
    booktitle = "Proceedings of the 49th Annual Meeting of the {A}ssociation for {C}omputational {L}inguistics: Human Language Technologies",
    month = jun,
    year = "2011",
    address = "Portland, Oregon, USA",
    publisher = "Association for Computational Linguistics",
    url = "https://aclanthology.org/P11-1076/",
    pages = "752--762"
}

@article{leacock2003c,
  author    = {Leacock, Claudia and Chodorow, Martin},
  title     = {C-rater: Automated scoring of short-answer questions},
  journal   = {Computers and the Humanities},
  volume    = {37},
  number    = {4},
  pages     = {389--405},
  year      = {2003},
  doi = {10.1023/A:1025779619903}
}

@inproceedings{sung2019pre,
    title = "Pre-Training {BERT} on Domain Resources for Short Answer Grading",
    author = "Sung, Chul  and
      Dhamecha, Tejas  and
      Saha, Swarnadeep  and
      Ma, Tengfei  and
      Reddy, Vinay  and
      Arora, Rishi",
    editor = "Inui, Kentaro  and
      Jiang, Jing  and
      Ng, Vincent  and
      Wan, Xiaojun",
    booktitle = "Proceedings of the 2019 Conference on Empirical Methods in Natural Language Processing and the 9th International Joint Conference on Natural Language Processing ({EMNLP}-{IJCNLP})",
    month = nov,
    year = "2019",
    address = "Hong Kong, China",
    publisher = "Association for Computational Linguistics",
    url = "https://aclanthology.org/D19-1628/",
    doi = "10.18653/v1/D19-1628",
    pages = "6071--6075"
}

@inproceedings{filighera2020fooling,
    author    = {Filighera, Anna and Steuer, Tim and Rensing, Christoph},
    title = {Fooling Automatic Short Answer Grading Systems},
    year = {2020},
    isbn = {978-3-030-52236-0},
    publisher = {Springer-Verlag},
    address = {Berlin, Heidelberg},
    url = {https://doi.org/10.1007/978-3-030-52237-7_15},
    doi = {10.1007/978-3-030-52237-7_15},
    booktitle = {Artificial Intelligence in Education: 21st International Conference, AIED 2020, Ifrane, Morocco, July 6–10, 2020, Proceedings, Part I},
    pages = {177–190},
    numpages = {14}
}

@inproceedings{bexte2022similarity,
    title = "Similarity-Based Content Scoring - A more Classroom-Suitable Alternative to Instance-Based Scoring?",
    author    = {Bexte, Marie and Horbach, Andrea and Zesch, Torsten},
    editor = "Rogers, Anna  and
      Boyd-Graber, Jordan  and
      Okazaki, Naoaki",
    booktitle = "Findings of the {A}ssociation for {C}omputational {L}inguistics: {ACL} 2023",
    month = jul,
    year = "2023",
    address = "Toronto, Canada",
    publisher = "Association for Computational Linguistics",
    url = "https://aclanthology.org/2023.findings-acl.119/",
    doi = "10.18653/v1/2023.findings-acl.119",
    pages = "1892--1903"
}

@article{bexte2024strengths,
  author    = {Bexte, Marie and Horbach, Andrea and Zesch, Torsten},
  title     = {Strengths and weaknesses of automated scoring of free-text student answers},
  journal   = {Informatik Spektrum},
  volume    = {47},
  pages     = {78--86},
  year      = {2024},
  doi       = {10.1007/s00287-024-01573-z}
}

@inproceedings{fischer2025nodegrade,
  author    = {Fischer, David Vincent and Haug, Jim and Schoppel, Paul and Abke, J{\"o}rg and Becker, Matthias and Hagel, Georg},
  title     = {Evaluation of a Node-based Automatic Short Answer Tool ``NodeGrade''},
  booktitle = {Proceedings of the European Conference on Software Engineering Education (ECSEE 2025)},
  year      = {2025},
  doi = {10.1145/3723010.3723021}
}

@inproceedings{urrutia2025unsupervised,
    title = "Unsupervised Automatic Short Answer Grading and Essay Scoring: A Weakly Supervised Explainable Approach",
    author = "Urrutia, Felipe  and
      Buc, Cristian  and
      Araya, Roberto  and
      Barriere, Valentin",
    editor = {Kochmar, Ekaterina  and
      Alhafni, Bashar  and
      Bexte, Marie  and
      Burstein, Jill  and
      Horbach, Andrea  and
      Laarmann-Quante, Ronja  and
      Tack, Ana{\"i}s  and
      Yaneva, Victoria  and
      Yuan, Zheng},
    booktitle = "Proceedings of the 20th Workshop on Innovative Use of {NLP} for Building Educational Applications ({BEA} 2025)",
    month = jul,
    year = "2025",
    address = "Vienna, Austria",
    publisher = "Association for Computational Linguistics",
    url = "https://aclanthology.org/2025.bea-1.4/",
    doi = "10.18653/v1/2025.bea-1.4",
    pages = "38--54",
    ISBN = "979-8-89176-270-1"
}

@inproceedings{zhao2026answer,
  author    = {Zhao, Cehao and Jiang, Xuhui and Qu, Huaren and Mao, Jiaxin and Guo, Jian},
  title     = {Evaluating Answer Leakage Robustness of LLM Tutors against Adversarial Student Attacks},
  booktitle = {Proceedings of the 64th Annual Meeting of the Association for Computational Linguistics},
  year      = {2026}
}

@misc{li2026jev,
  title         = {JEV-as-a-Judge: Accept {W}hen {C}onfident, {E}scalate {W}hen {U}nsure},
  author        = {Li, Yubo and Miao, Yidi and Krishnan, Ramayya and Padman, Rema},
  year          = {2026},
  eprint        = {2609.26550},
  archivePrefix = {arXiv},
  primaryClass  = {cs.AI},
  url           = {https://arxiv.org/abs/2609.26550},
  publisher = {arXiv preprint},
  doi           = {10.48550/arXiv.2609.26550}
}

@inproceedings{zheng2023judging,
    author = {Zheng, Lianmin and Chiang, Wei-Lin and Sheng, Ying and Zhuang, Siyuan and Wu, Zhanghao and Zhuang, Yonghao and Lin, Zi and Li, Zhuohan and Li, Dacheng and Xing, Eric P. and Zhang, Hao and Gonzalez, Joseph E. and Stoica, Ion},
    title = {Judging LLM-as-a-judge with MT-bench and Chatbot Arena},
    year = {2023},
    publisher = {Curran Associates Inc.},
    address = {Red Hook, NY, USA},
    booktitle = {Proceedings of the 37th International Conference on Neural Information Processing Systems},
    articleno = {2020},
    numpages = {29},
    location = {New Orleans, LA, USA},
    series = {NIPS '23}
}

@inproceedings{marvaniya2018creating,
    author = {Marvaniya, Smit and Saha, Swarnadeep and Dhamecha, Tejas I. and Foltz, Peter and Sindhgatta, Renuka and Sengupta, Bikram},
    title = {Creating Scoring Rubric from Representative Student Answers for Improved Short Answer Grading},
    year = {2018},
    isbn = {9781450360142},
    publisher = {Association for Computing Machinery},
    address = {New York, NY, USA},
    url = {https://doi.org/10.1145/3269206.3271755},
    doi = {10.1145/3269206.3271755},
    booktitle = {Proceedings of the 27th ACM International Conference on Information and Knowledge Management},
    pages = {993–1002},
    numpages = {10},
    location = {Torino, Italy},
    series = {CIKM '18}
}

@inproceedings{chamieh2024,
  author    = {Chamieh, Imran and Zesch, Torsten and Giebermann, Klaus},
  title     = {{LLMs} in Short Answer Scoring: Limitations and Promise of Zero-Shot and Few-Shot Approaches},
  booktitle = {Proceedings of the 19th Workshop on Innovative Use of NLP for Building Educational Applications (BEA 2024)},
  pages     = {309--315},
  year      = {2024},
  publisher = {Association for Computational Linguistics},
  url       = {https://aclanthology.org/2024.bea-1.25}
}

@inproceedings{mizumoto2019,
  author    = {Mizumoto, Tomoya and Ouchi, Hiroki and Isobe, Yoriko and Reisert, Paul and Nagata, Ryo and Sekine, Satoshi and Inui, Kentaro},
  title     = {Analytic Score Prediction and Justification Identification in Automated Short Answer Scoring},
  booktitle = {Proceedings of the 14th Workshop on Innovative Use of NLP for Building Educational Applications (BEA 2019)},
  pages     = {316--325},
  year      = {2019},
  publisher = {Association for Computational Linguistics},
  doi       = {10.18653/v1/W19-4433}
}

@article{jonsson2007,
title = {The use of scoring rubrics: Reliability, validity and educational consequences},
journal = {Educational Research Review},
volume = {2},
number = {2},
pages = {130-144},
year = {2007},
issn = {1747-938X},
doi = {10.1016/j.edurev.2007.05.002},
url = {https://www.sciencedirect.com/science/article/pii/S1747938X07000188},
author = {Anders Jonsson and Gunilla Svingby}
}

\appendix
\renewcommand{\thesection}{Annex \Alph{section}.}

\newpage
\section{Prompts used for the Evaluation E1}
\label{annex:promptsE1}

\begin{promptbox}{Evaluation Prompt for LLMs}
The submission is a student's short answer to this question. The reference submission is a correct answer written by the teacher. Grade how well the student's answer matches the meaning of the reference answer. Accept different wording and extra correct detail. Do not penalize spelling or grammar.

Question: \texttt{<question>}\\
Reference answer: \texttt{<reference answer>}\\
Submission:\texttt{<student answer>}
\end{promptbox}

\begin{promptbox}{Correctness Rubric used in Auto-Rubric}
name = "correctness",\\
weight = 1.0,\\
requirement "How correct and complete is the student's answers compared with the reference answer, for this question?",\\
options = [\\
("Completely wrong: incorrect, irrelevant, or contradicts the reference.", 0.0),\\
("Mostly wrong: touches a relevant idea, but the key point is missing or wrong.", 0.25)\\
("Partially correct: about half the key ideas, or right with a significant error.", 0.5),\\
("Mostly correct: the key idea is right but incomplete or slightly imprecise.", 0.75),\\
("Completely correct: conveys all key ideas of the reference; wording may differ.", 1.0)],\\
scale\_type = "ordinal"
\end{promptbox}
\newpage
\section{Prompts used for the Evaluation E2}
\label{annex:promptsE2}

\begin{promptbox}{Evaluation Prompt for DM with BetterEd2026 Dataset}
This is a tutoring conversation about the learning objective: \texttt{<learning objective>}".\\
The tutor asked the questions below, one per turn, separated by [SEP]:\\
Question:\texttt{<question>}

The submission is the student's answers, one per turn, separated by [SEP]. \\
The reference submission is an example of a good answer for each turn. \\
Judge each criterion on the student's answers across all turns. Do not penalize transcription errors, filler words, or grammar.
\end{promptbox}

\begin{promptbox}{Example evaluation of E2}
This is a tutoring conversation about the learning objective: \textit{"LO 1: Explain why context is important (e.g. few shot, COT)"}.

The tutor asked the questions below, one per turn, separated by [SEP]:

Question:
\textit{"Why might the AI struggle if it only uses its general training? [SEP] Think about a library. If you have to write a report, is it easier to guess from memory or have the book open in front of you? [SEP] Exactly! So, if we add instructions on *how* to think, like in Chain of Thought, how does that help the AI even more? [SEP] It's okay! Imagine taking a quiz with your notebook open. How do those notes change how you answer?"}

The submission is the student's answers, one per turn, separated by [SEP].

Submission:
\textit{"ng AA model or an LLM to be more specific is only trained with a certain set of cut of knowledge. So if for example a user asked a specific question on the latest event or the latest information about a certain topic. So the AI may not have the correct and complete context to answer the question. So it would be best that when user is answering the two [SEP] if we provide additional instructions or we improve the system prompt for example um when sending question or query to the AI. So it actually guides the model on how it should behave and then how it would process the um the question on a step-by-step basis. So um"}

The reference submission is an example of a good answer for each turn. 

Reference:
\textit{"Because if question is not in its training data, it might halluciate. It's like giving the AI a cheat sheet. If it doesn't have the context, it might just guess or use old information that is incorrect. [SEP] It helps it because it has the right facts in front of it. [SEP] It uses the context as a reference to help give a more accurate answer. [SEP] I use the notes as guide to write my answers"}

Judge each criterion on the student's answers across all turns. Do not penalize transcription errors, filler words, or grammar.

Output:\\
\textbf{Jev} = \{ Mentions that context provides specific or updated information.:1,\\
Explains that general training might be insufficient for specific tasks.:1,\\
Uses an analogy like a 'cheat sheet' or 'reference' to describe context.:0,\\
Connects context to accuracy.:1,\\
Identifies that context is used as a guide to generate the answer.:1,\\
Relates notes/context to improved performance.:1\}

\textbf{Gemini} = \{ Mentions that context provides specific or updated information.:1,\\
Explains that general training might be insufficient for specific tasks.:1,\\
Uses an analogy like a 'cheat sheet' or 'reference' to describe context.:0,\\
Connects context to accuracy.:1,\\
Identifies that context is used as a guide to generate the answer.:1,\\
Relates notes/context to improved performance.:1\}

\end{promptbox}
\newpage
\section{Explored models for inter-rater agreement}
\label{annex:models}

To test how different models, text characteristics, text similarity, and human rating affect the inter-rate agreement, we estimated five mixed effects logistic regression models (Equations \ref{eq:model1}-\ref{eq:model5}). 

Equation \ref{eq:model1} tests whether inter-rater agreement differs across LLMs/DMs alone. Equation \ref{eq:model2} tests the possible relation of inter-rater agreement with text characteristics:  text length and readability metrics of the rubric $(l_{r,i}, \text{ARI}_{r,i})$ and student answer, $(l_{s,i}, \text{ARI}_{s,i})$. 

We also tested whether the agreement depends on text similarity ($S_i$), revised Bloom Taxonomy of the rubric ($\text{bloom}_i$), and the human rater score ($\text{rater1}$) (in Equation \ref{eq:model3}). Text rubric and student answer were mapped to vectors using 'all-MiniLM-L6-v2' embedding model. The similarity score was computed as the cosine similarity of the rubric and student answer vectors. The bloom level of a given rubric, $\text{bloom}_i$, was estimated using a pre-trained DistilBERT model trained on Lau's dataset (as described in our previous work, \cite{castanares2026}).  

We hypothesize that ratings can be asymmetric, i.e., it is easier for models to mark an item as met ($r=1$) than unmet ($r=0$).  We first checked this possible asymmetry considering the LLM/DM alone (see Equation \ref{eq:model4}). Next, we included similarity metrics with human rating (see Equation \ref{eq:model5}).

\begin{equation}
\begin{aligned}
\log \left[ \frac{P_{ij}}{1 - P_{ij}} \right] =  &\beta_0 + \mathbf{model}_{ij}^\top \boldsymbol{\beta}_1 + u_i + v_j
\end{aligned}
\label{eq:model1}
\end{equation}

\begin{equation}
\begin{aligned}
\log \left[ \frac{P_{ij}}{1 - P_{ij}} \right] =  & \beta_0 + \mathbf{model}_{ij}^\top \boldsymbol{\beta}_1 + \beta_2 l_{r,i} + \beta_3 \text{ARI}_{r,i} \\
&+ \beta_4 l_{s,i} + \beta_5 \text{ARI}_{s,i} + u_i + v_j 
\end{aligned}
\label{eq:model2}
\end{equation}

\begin{equation}
\begin{aligned}
\log \left[ \frac{P_{ij}}{1 - P_{ij}} \right] =  & \beta_0 + \mathbf{model}_{ij}^\top \boldsymbol{\beta}_1 + \beta_6{S_i} + \beta_7{\text{bloom}_i} \\
&+ \beta_8{\text{rater1}_i}+ u_i + v_j 
\end{aligned}
\label{eq:model3}
\end{equation}
\begin{equation}
\begin{aligned}
\log \left[ \frac{P_{ij}}{1 - P_{ij}} \right] =  & \beta_0 + (\mathbf{model}_{ij}^\top \times \text{rater1}_{i}) \boldsymbol{\beta}_8 + u_i + v_j 
\end{aligned}
\label{eq:model4}
\end{equation}

\begin{equation}
\begin{aligned}
\log \left[ \frac{P_{ij}}{1 - P_{ij}} \right] =  & \beta_0 + (\mathbf{model}_{ij}^\top \times \text{rater1}_{i}) \boldsymbol{\beta}_8 + \beta_9(S_i \times \text{rater1}_{i}) + u_i + v_j 
\end{aligned}
\label{eq:model5}
\end{equation}

\newpage
\section{Accuracy and Latency of LLMs and DMs}
\label{annex:pareto}

\begin{table}[htbp!]
\centering
\caption{The performance of LLMs and DMs across different dataset using E1 evaluation}
\begin{tabular}{llrrrrrr}
\toprule
judge & Dataset & n & MAE & RMSE & pearson & spearman & latency(sec/entry) \\
\midrule
\multirow{8}{*}{claudeO55} & Beetle & 758 & 0.21 & 0.30 & 0.70 & 0.69 & 0.34 \\
 & CU-NLP & 34 & 0.30 & 0.36 & 0.42 & 0.39 & 0.51 \\
 & DigiKlausur & 125 & 0.20 & 0.27 & 0.65 & 0.63 & 0.42 \\
 & Mohler & 118 & 0.15 & 0.24 & 0.78 & 0.85 & 0.31 \\
 & SAF & 475 & 0.16 & 0.27 & 0.60 & 0.56 & 0.41 \\
 & SciEntsBank & 2182 & 0.20 & 0.28 & 0.77 & 0.77 & 0.31 \\
 & Stita & 72 & 0.17 & 0.22 & 0.64 & 0.51 & 0.45 \\
 & BetterEd2026 & 248 & 0.22 & 0.30 & 0.55 & 0.53 & 1.01 \\
\midrule
\multirow{8}{*}{gemini35FL} & Beetle & 762 & 0.23 & 0.33 & 0.66 & 0.66 & 0.22 \\
 & CU-NLP & 34 & 0.22 & 0.30 & 0.53 & 0.41 & 0.19 \\
 & DigiKlausur & 127 & 0.21 & 0.33 & 0.53 & 0.47 & 0.66 \\
 & Mohler & 118 & 0.18 & 0.28 & 0.68 & 0.70 & 0.17 \\
 & SAF & 489 & 0.18 & 0.29 & 0.62 & 0.56 & 0.32 \\
 & SciEntsBank & 2193 & 0.22 & 0.32 & 0.72 & 0.72 & 0.21 \\
 & Stita & 73 & 0.19 & 0.24 & 0.60 & 0.52 & 0.18 \\
 & BetterEd2026 & 248 & 0.22 & 0.29 & 0.59 & 0.57 & 0.55 \\
\midrule
\multirow{8}{*}{gpt41} & Beetle & 703 & 0.23 & 0.32 & 0.65 & 0.64 & 0.69 \\
 & CU-NLP & 27 & 0.28 & 0.31 & 0.72 & 0.68 & 0.74 \\
 & DigiKlausur & 102 & 0.20 & 0.27 & 0.66 & 0.62 & 0.72 \\
 & Mohler & 105 & 0.16 & 0.24 & 0.71 & 0.71 & 0.77 \\
 & SAF & 367 & 0.16 & 0.26 & 0.60 & 0.54 & 0.71 \\
 & SciEntsBank & 1784 & 0.22 & 0.30 & 0.72 & 0.72 & 0.71 \\
 & Stita & 54 & 0.19 & 0.24 & 0.60 & 0.49 & 0.81 \\
 & BetterEd2026 & 233 & 0.31 & 0.39 & 0.36 & 0.35 & 2.36 \\
\midrule
\multirow{8}{*}{jev} & Beetle & 762 & 0.22 & 0.31 & 0.67 & 0.66 & 0.03 \\
 & CU-NLP & 34 & 0.21 & 0.30 & 0.43 & 0.45 & 0.04 \\
 & DigiKlausur & 127 & 0.23 & 0.29 & 0.58 & 0.51 & 0.03 \\
 & Mohler & 118 & 0.14 & 0.21 & 0.74 & 0.78 & 0.03 \\
 & SAF & 489 & 0.20 & 0.28 & 0.59 & 0.51 & 0.03 \\
 & SciEntsBank & 2193 & 0.20 & 0.29 & 0.74 & 0.74 & 0.03 \\
 & Stita & 73 & 0.18 & 0.24 & 0.53 & 0.38 & 0.03 \\
 & BetterEd2026 & 248 & 0.22 & 0.30 & 0.57 & 0.55 & 0.04 \\
\midrule
\multirow{8}{*}{laya} & Beetle & 762 & 0.31 & 0.37 & 0.46 & 0.43 & 0.15 \\
 & CU-NLP & 34 & 0.21 & 0.26 & -0.06 & -0.04 & 0.28 \\
 & DigiKlausur & 127 & 0.31 & 0.36 & 0.33 & 0.24 & 0.20 \\
 & Mohler & 118 & 0.28 & 0.32 & 0.37 & 0.42 & 0.14 \\
 & SAF & 489 & 0.28 & 0.33 & 0.30 & 0.27 & 0.25 \\
 & SciEntsBank & 2193 & 0.35 & 0.41 & 0.31 & 0.32 & 0.17 \\
 & Stita & 73 & 0.32 & 0.37 & 0.14 & 0.13 & 0.27 \\
 & BetterEd2026 & 248 & 0.46 & 0.55 & 0.21 & 0.16 & 1.10 \\
\midrule
\multirow{8}{*}{layaTD} & Beetle & 762 & 0.27 & 0.32 & 0.47 & 0.46 & 0.11 \\
 & CU-NLP & 34 & 0.35 & 0.39 & 0.08 & 0.17 & 0.31 \\
 & DigiKlausur & 127 & 0.30 & 0.34 & 0.33 & 0.24 & 0.19 \\
 & Mohler & 118 & 0.23 & 0.27 & 0.39 & 0.45 & 0.13 \\
 & SAF & 489 & 0.27 & 0.31 & 0.28 & 0.20 & 0.49 \\
 & SciEntsBank & 2193 & 0.33 & 0.38 & 0.31 & 0.32 & 0.23 \\
 & Stita & 73 & 0.24 & 0.30 & 0.00 & -0.13 & 0.55 \\
 & BetterEd2026 & 248 & 0.46 & 0.55 & 0.28 & 0.22 & 1.33 \\
\bottomrule
\end{tabular}
\end{table}
\newpage
\section{Regression results}
\label{annex:results}

\begin{table}[htbp]
\small
\caption{Fitted coefficients to the inter-rater agreement models defined in \ref{annex:models}}
\label{tab:agreement-regression}
\begin{minipage}{\textwidth}
\centering
\begin{tabular}{@{}ll r@{\,}l r@{\,}l r@{\,}l r@{\,}l r@{\,}l @{}}
\toprule
Models & & \multicolumn{2}{c}{(2)} & \multicolumn{2}{c}{(3)} & \multicolumn{2}{c}{(4)} & \multicolumn{2}{c}{(5)} & \multicolumn{2}{c}{(6)} \\
\midrule
intercept & $\beta_0$ & 0.81 & *** & 0.83 & *  & 0.33 &  & 0.53 & *** & 3.19 & *** \\
\midrule
Xij & model (base = claudeO55) (gemini) & 0.10 &     & 0.10 &   & 0.11 &     & & &\\
 & model (base = claudeO55) (jev)       & 0.21 & *** & 0.21 & * & 0.22 & *** & & & \\
 & $l_r$                                &      &     & 0.01 &   &      &     & & & \\
 & $l_s$                                &      &     & < 0.001 &   &      &     & & & \\
 & $\text{ARI}_r$                       &      &     & -0.01 &   &      &     & & & \\
 & $\text{ARI}_r$                       &      &     & < 0.001 &   &      &     & & & \\
 & $S$                                  &      &     &  &   & 2.50 & ***  & & & \\
 & $\text{bloom}(b=1)$                  &      &     &  &   & 0.26 &  & & & & \\
 & $\text{bloom}(b=3)$                  &      &     &  &   & 0.36 &  & & & & \\
 & $\text{rater1}(r=0)$                 &      &     &  &   & 0.79 & *** & 1.00 & *** & 0.79 & *** \\
\addlinespace
 & $\text{model} \times \text{rater1} ,(\text{gemini}, r=0)$ & & & & & &  & -0.62 & ** &-0.67 & **\\
 & $\text{model} \times \text{rater1} ,(\text{gemini}, r=1)$  & & & & & & & 0.27  & *** & 0.29 & *** \\
 & $\text{model} \times \text{rater1} ,(\text{jev}, r=0)$     & & & & & & & -0.82  & *** & -0.88 & *** \\
 & $\text{model} \times \text{rater1} ,(\text{jev}, r=1)$     & & & & & & & 0.43  & *** & 0.47 & *** \\
 & $S \times \text{rater1}(r=0)$ & & & & & & & & & -10.70 & *** \\
 & $S \times \text{rater1}(r=1)$ & & & & & & & & & 4.22 & *** \\
\midrule
$R^2$ & &  0.016 & & 0.0019 & & 0.03 & & 0.02 & & 0.09 & \\
$AIC$ & &  2135 & & 2142 & & 2086 & & 2113 & & 1982 & \\
Train: AUC & &  0.52 & & 0.53 & & 0.62 & & 0.58 & & 0.69 & \\
Test: AUC & &  0.52 & & 0.50 & & 0.58 & & 0.59 & & 0.62 & \\
Test: Macro F1-score & &  0.62 & & 0.62 & & 0.64 & & 0.62 & & 0.66 & \\
\bottomrule
\end{tabular}

\vspace{4pt}
\raggedright\footnotesize
\textit{Note:} All mixed-effects logistic regression models predict the log-odds of agreement ($Y_{ij} = 1$) between the human rater (rater1) and automated judge $j$ on rubric–student answer pair $i$, with random intercepts for item/pair and model. Here, $S$ denotes mean-centered semantic cosine similarity computed from all-MiniLM-L6-v2 embeddings (where higher values indicate greater cosine similarity between the rubric text and student response, rather than distance).

\end{minipage}
\end{table}

\newpage
\section{Log-odds Forest plot}
\label{annex:resultslogodds}

\begin{figure}[htbp]
\centering
\includegraphics[width=0.80\textwidth,keepaspectratio]{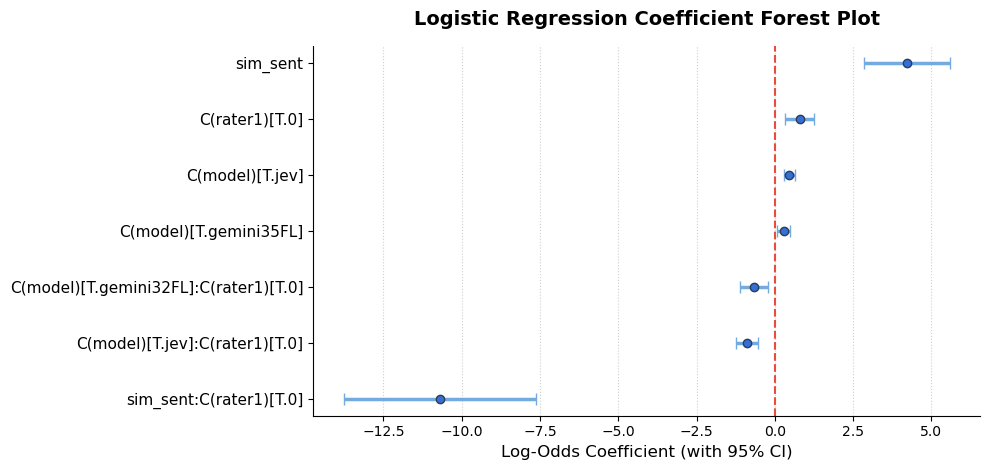}
\caption{The contribution of different predictor to the inter-rater agreement from the fitted logistic regression model}
\label{fig:LogOdds}
\end{figure}

The asymmetric impact is visualized in the log-odds Forest plot (see Figure \ref{fig:LogOdds}). Consistent with previous observation (in Equation (2)), using jev shows more positive log-odds for met rating ($r=1$) relative to claude055; however, the interaction term (C[model][T.jev] x C(rater1)[T.0]) has a negative main effect offsetting the gain. More disagreement is associated using Jev for rubric-answer pair rated as unmet ($r=0$). With sentence similarity $S$, we found that items rated as met ($r=1$) and have high sentence similarity score show higher log-odds of inter-rater agreement. As for the opposite case items rated as unmet ($r=0$), a higher sentence similarity is associated with stronger disagreement. 

\end{document}